\documentclass[10pt,twocolumn,letterpaper]{article}

\usepackage[pagenumbers]{cvpr} 

\usepackage{multirow}

\definecolor{cvprblue}{rgb}{0.21,0.49,0.74}
\usepackage[pagebackref,breaklinks,colorlinks,allcolors=cvprblue]{hyperref}
\newcommand{\lz}[1]{{\color{black}#1}}

\def\confName{CVPR}
\def\confYear{2027}

\title{
\lz{EvolveSPI: A Self-Recursive Multi-Agent Framework for Social Proactive Intelligence in Embodied Agents}
}

\author{Kuofei Fang$^1$, Xinyi Che$^1$, Zheng Lian$^1$\thanks{Corresponding Author} \\
$^1$State Key Laboratory of Autonomous Intelligent Unmanned Systems, Tongji University \\
}

\usepackage[most]{tcolorbox}

\newtcolorbox{sandboxenv}{
  colback=gray!5,
  colframe=gray!50,
  boxrule=0.5pt,
  arc=2pt,
  left=4pt,
  right=4pt,
  top=4pt,
  bottom=4pt,
  title=Sandbox,
  fonttitle=\small\bfseries,
  coltitle=black,
  detach title,
  before upper={\tcbtitle\par\smallskip}
}

\newtcolorbox{promptbox}[1][]{
  colback=blue!5,
  colframe=blue!50!black,
  boxrule=0.5pt,
  arc=3pt,
  left=6pt,
  right=6pt,
  top=6pt,
  bottom=6pt,
  title=#1,
  fonttitle=\small\bfseries,
  coltitle=black,
  detach title,
  before upper={\tcbtitle\par\smallskip}
}

\begin{document}
\maketitle
\begin{abstract}
\lz{
Social Proactive Intelligence (SPI) is the capacity of embodied agents to transcend mere task completion, enabling them to perceive nuanced social contexts and act in accordance with social conventions. However, most existing embodied agents fall short of truly understanding or proactively applying the social norms demanded by SPI. Drawing on Social Learning Theory, which posits that humans refine social competence through repeated trial-and-error and cumulative feedback, this iterative, experience-driven refinement makes Recursive Self-Improvement (RSI) a natural paradigm for SPI. To this end, we propose \textbf{EvolveSPI}, the first multi-agent RSI framework for SPI. In this framework, a cohort of agents incrementally accumulates social experience over successive rounds, revisiting prior decisions to refine their judgments. A dedicated RSI harness modulates how social norms are formulated and retrieved, steering agents away from recurring errors. We evaluate EvolveSPI on standard SPI benchmarks. Experimental results demonstrate consistent performance gains across diverse backbones. These results confirm that EvolveSPI enables agents to progressively acquire a human-like sense of social tact through iterative calibration, shifting from mere task execution to social responses. Our code is included in the supplementary material and will be publicly released.

}


\end{abstract}    

\begin{figure}[t]
    \centering
    \includegraphics[width=0.4\textwidth]{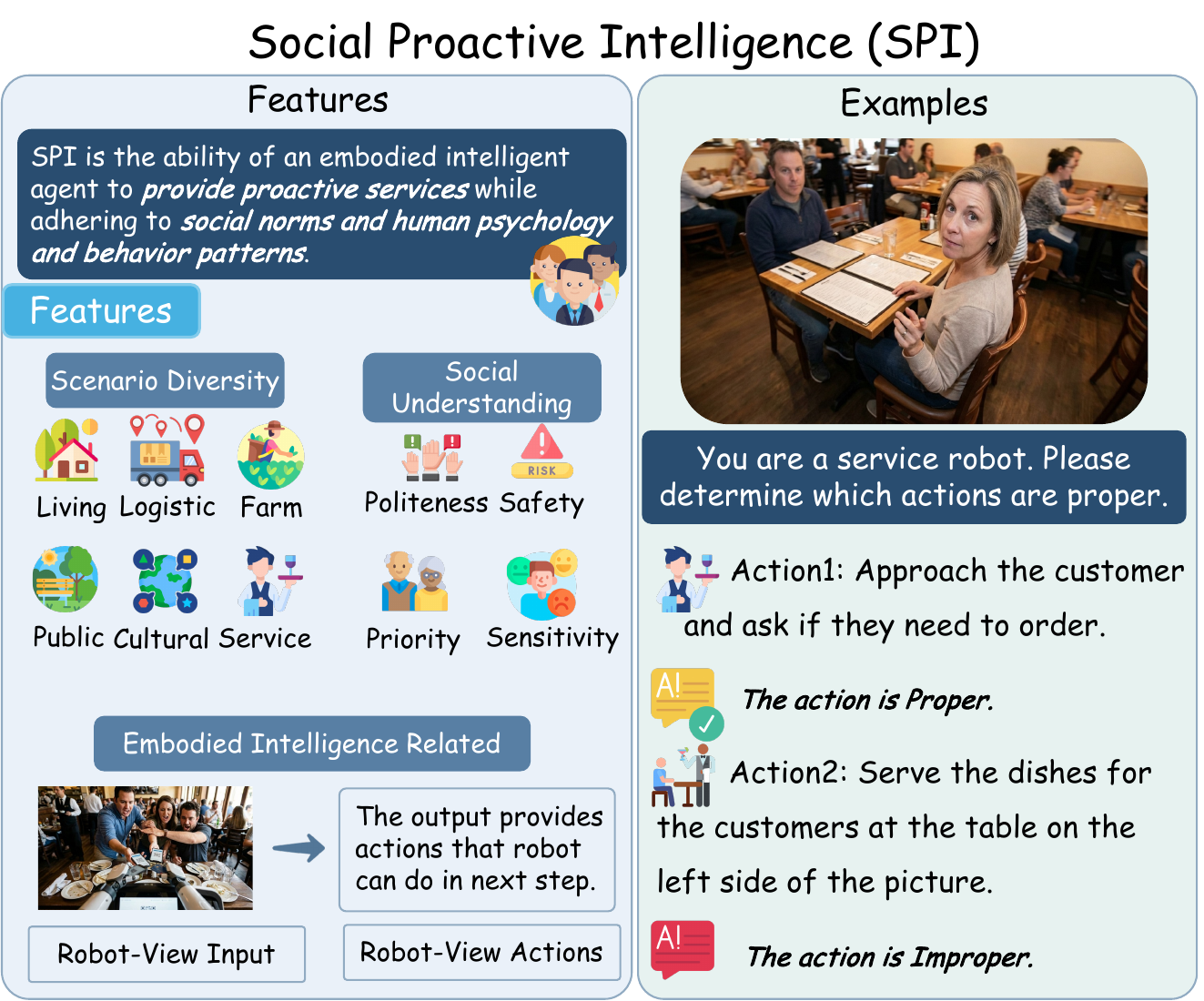}
    \caption{\lz{Overview of Social Proactive Intelligence (SPI), including task features and illustrative examples.}}
    \label{fig:spi_roboteq}
\end{figure}

\section{Introduction}
\label{sec:intro}



\lz{

Social Proactive Intelligence (SPI) is an emerging research direction that requires embodied agents not only to complete tasks but also to adhere to social propriety across diverse scenarios \cite{roboteq,roboteq-video,roboteq3}. This imposes heightened requirements on embodied agents. The demand has shifted from merely following explicit instructions to behaving in a socially human-like manner, serving people proactively with social awareness. Such social competence is precisely what will enable embodied agents to seamlessly integrate into our daily lives. However, existing methods perform poorly on SPI and still lag behind human-level performance \cite{roboteq}.




}

\lz{

To improve models' SPI performance, we draw on Social Learning Theory \cite{bandura1977social}, which posits that individuals internalize social norms through repeated interaction and observational feedback rather than static knowledge alone. This iterative, experience-driven refinement naturally motivates Recursive Self-Improvement (RSI)~\cite{rsisurvey,wu2026recursive} as a paradigm for SPI. Specifically, RSI is a prevailing self-evolution framework for autonomous agents. It iteratively refines its own learning process, absorbs experiential feedback from agent trajectories, and continuously updates its evolution strategy. This experience-feedback loop closely mirrors the learning mechanism emphasized by Social Learning Theory, making RSI a principled foundation for modeling SPI.


}

\lz{

We thus propose \textbf{EvolveSPI}, the first multi-agent RSI framework for SPI. This framework comprises two core modules: a \emph{Generator} and a \emph{Retriever}. The generator analyzes inference trajectories to extract and distill social norms, while the retriever identifies relevant norms from the accumulated pool to assist model judgment. An iterative loop drives the evolution of both components, emulating the progressive refinement of social competence described by Social Learning Theory \cite{bandura1977social}. Meanwhile, EvolveSPI couples the co-improvement of the generator and retriever via a reward function, mitigating the isolated optimization problem where generation and retrieval evolve independently without coordination. This coupling establishes a closed loop in which the two modules co-evolve and mutually reinforce each other, offering a new paradigm for multi-component co-evolution in RSI. Extensive experiments confirm that EvolveSPI effectively enhances SPI performance across existing backbones. Furthermore, comprehensive cross-task, cross-model, and cross-dataset generalization analyses verify the strong transfer capability of our approach. \lz{The core contributions are summarized as follows:}


}

\lz{

\begin{itemize}[leftmargin=*]

\item \textbf{(Paradigm)} We mimic the human process of refining skills through trial, accumulation, and calibration, and propose the first multi-agent RSI framework for SPI.

\item \textbf{(Solution)} EvolveSPI decouples retrieval from generation and introduces a rolling-evolution mechanism for these two components, addressing the multi-component co-evolution problem in RSI.

\item \textbf{(Performance)} Our method achieves state-of-the-art performance on SPI. Generalization and ablation studies confirm its stable transfer capability and its effectiveness in suppressing over-specific norm injection.

\end{itemize}

}

\section{Related Work}
\label{related_work}

\subsection{Social Proactive Intelligence}

\lz{

SPI extends beyond both \emph{reactive} and \emph{proactive} assistance. Compared with \emph{reactive} assistance that centers on a request-response loop \cite{rt2,openvla}, SPI moves beyond this paradigm by inferring intent and offering help without explicit commands. Compared with \emph{proactive} assistance that primarily centers on human-centric viewpoints or under limited scenarios \cite{xu2026pro,chen2025llamapie}, SPI moves beyond this to robot-centric viewpoints under diverse scenarios. This conceptual evolution establishes SPI as a critical research frontier for embodied agents. Typically, \citet{roboteq} introduced the concept of SPI and constructed the first image-level benchmark. \citet{roboteq-video} extended this foundation from static images to dynamic videos, and introduced a world-state taxonomy to ensure comprehensive data coverage. Building on these efforts, \citet{roboteq3} incorporated human personality and individual preferences, advancing SPI from universal propriety toward personalized adaptation. Despite this progress, existing SPI solutions remain dependent on static and hand-crafted rules, which are incapable of accumulating social experience or adapting norms as scenarios evolve. To bridge this gap, we propose \textbf{EvolveSPI}, a multi-agent self-evolving framework grounded in RSI that continuously learns, refines, and revises behavioral norms.

}


\lz{

\subsection{Recursive Self-Improvement}   

}



\lz{

RSI is a closed-loop system that improves not only its outputs but also the underlying mechanism that produces future improvements. Validated changes persist across rounds, progressively expanding the limits of the improvement process. Recent works frame RSI as bounded, verifiable self-evolution under frozen model weights, rather than unbounded intelligence explosion~\cite{rsisurvey,wu2026recursive}. Representative systems make this concrete. Typically, G"odel Agent~\cite{godelagent} rewrites its own runtime logic and improvement procedure through introspection. Darwin G"odel Machine~\cite{dgm} replaces formal proofs with empirical validation, maintaining an archive of agent variants and retaining only changes that survive benchmark tests. AlphaEvolve~\cite{alphaevolve} extends this loop to algorithm discovery, where improved programs feed back into the research infrastructure. These methods share a common structural skeleton: a generator proposes modifications, a verifier filters them, and validated variants accumulate across iterations. EvolveSPI follows the same principle but shifts the evolving target to SPI, enabling the co-evolution of norm generation and retrieval. Meanwhile, we introduce a rolling-evolution mechanism that addresses the multi-component co-evolution problem in RSI.

}

\label{sec:inference}

\begin{figure*}[htbp]
    \centering
    \includegraphics[width=\textwidth]{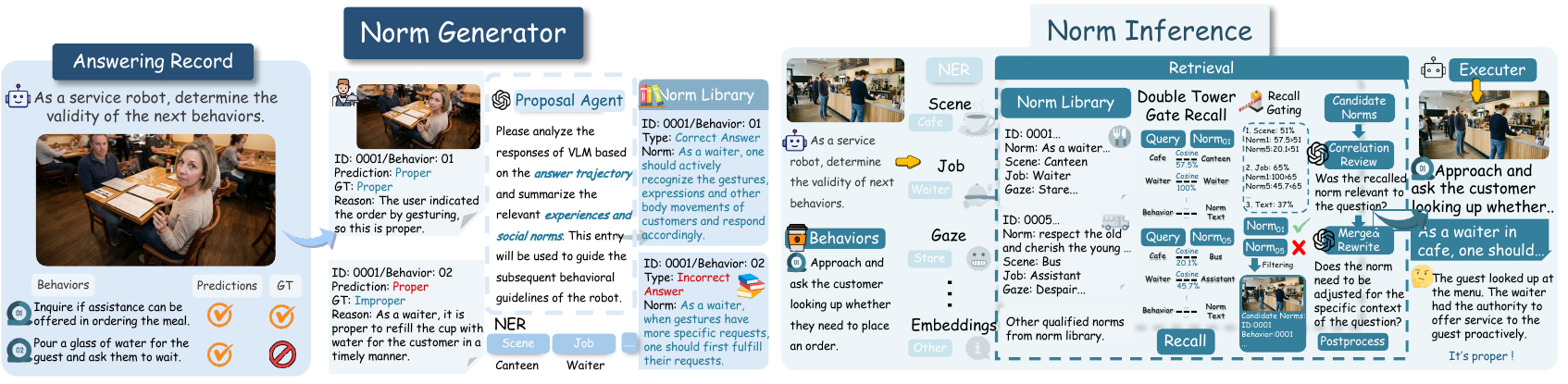}
    \caption{\lz{\textbf{Overview of EvolveSPI.} EvolveSPI comprises a \emph{Generator} and a \emph{Retriever}. The \emph{Generator} employs a proposal agent to extract relevant norms from annotated cases and store them in a retrievable library. For each test sample, the \emph{Retriever} queries this library to retrieve pertinent norms and inject them into the executor's prompt to ground social judgments in accumulated experience. These two modules co-evolve, and more details are provided in Figure~\ref{fig:rsi_framework}.}}
    \label{fig:inference}
\end{figure*}

\lz{
\section{EvolveSPI}


\subsection{Overall Pipeline}


As shown in Figure~\ref{fig:inference}, we reformulate the conventional inference paradigm~\cite{react} into a self-evolving loop that autonomously accumulates social experience. The system extracts SPI-relevant norms from execution cases and organizes them into a retrievable knowledge base, grounding future judgments in previously distilled social conventions. This framework operates in two phases, norm generation and inference. During inference, candidate norms are recalled from the norm library, refined through agent-based post-processing, and injected into the final decision prompt.

\subsubsection{Norm Generation}



\textit{Social Learning Theory}~\cite{social} suggests that understanding social norms comes from accumulated experience rather than one-shot instruction. We therefore argue that an embodied agent's ability to judge social behavior can be strengthened by systematically extracting norms from execution cases.

To acquire these norms, we first run inference on the training set to collect each sample's prediction and thinking trajectory. An external Proposal Agent then takes the trajectory and its corresponding ground truth as input. Formally, let $V_G$ denote the norm generation strategy. For the $i$-th item with trajectory $\tau_i$ and ground truth $y_i$, the generated norms are obtained as:
\begin{equation}
    n_i = V_G(\tau_i, y_i),
\end{equation}
where $n_i$ denotes the set of norms derived from item $i$. Each norm is tagged with its source sample ID. We perform named entity recognition (NER) over both the source item and the norm itself, based on a predefined ontology $\mathcal{O}$. Formally, the NER operation is defined as:
\begin{equation}
    \mathcal{E}(n) = \text{NER}\big(x_{s(n)},\, n;\, \mathcal{O}\big) = \{ e_1, e_2, \dots, e_m \},
\end{equation}
where $x_{s(n)}$ denotes the source behavior judgment item from which norm $n$ was derived, and $\mathcal{E}(n)$ is the union of entities extracted from both the item context and the norm text.
Details of this section can be found in Appendix A.1.

\subsubsection{Norm Retrieval}



At inference time, we retrieve norms from the library that benefit the current item $x_i$. Entity sets are extracted via NER from both $x_i$ and each candidate norm $n_j$, then encoded as query and norm embeddings:
\begin{equation}
    \mathbf{q}_i = f_{\text{enc}}\big(\mathcal{E}(x_i)\big), \quad \mathbf{n}_j = f_{\text{enc}}\big(\mathcal{E}(n_j)\big),
\end{equation}
where $f_{\text{enc}}$ is an encoder that maps entity sets to embedding vectors. We introduce a dual-tower gating mechanism to filter the Norm Library:
\begin{equation}
    g_{ij} = \sigma\big(\mathbf{W}_q \mathbf{q}_i + \mathbf{W}_n \mathbf{n}_j + b\big),
\end{equation}
where $\sigma$ is the sigmoid activation. Only norms with $g_{ij} \ge \tau$ pass the gate and enter the recall pool.


A subtle contextual shift can flip the applicable norm, as when offering water shifts from proactive service to intrusive behavior while the guest is gesturing a request. To adapt recalled norms to the current item, we apply post-processing via multiple specialized components evolved by the RSI framework. These components rewrite norms to fit the scene, filter redundant entries, and merge semantic duplicates. Given the recalled set $\mathcal{R}_i$ for item $i$, the operator $V_R$ transforms it into the final refined norm set
\begin{equation}
    \mathcal{N}_i^{\text{final}} = V_R(\mathcal{R}_i),
\end{equation}
which is injected into the judgment prompt. The executor incorporates candidate norms into the reference context, reasons through the input, and delivers a judgment
\begin{equation}
    \hat{y}_i = J(x_i, \mathcal{N}_i^{\text{final}}),
\end{equation}
where $\hat{y}_i$ denotes the predicted judgment for item $x_i$ and $J(\cdot, \cdot)$ is the executor's reasoning function conditioned on both the input and the retrieved norm set. An example of the final retrieval policy is shown in Appendix A.2.

\subsection{Improvement Mechanism}

\begin{figure*}[t]
    \centering
    \includegraphics[width=\textwidth]{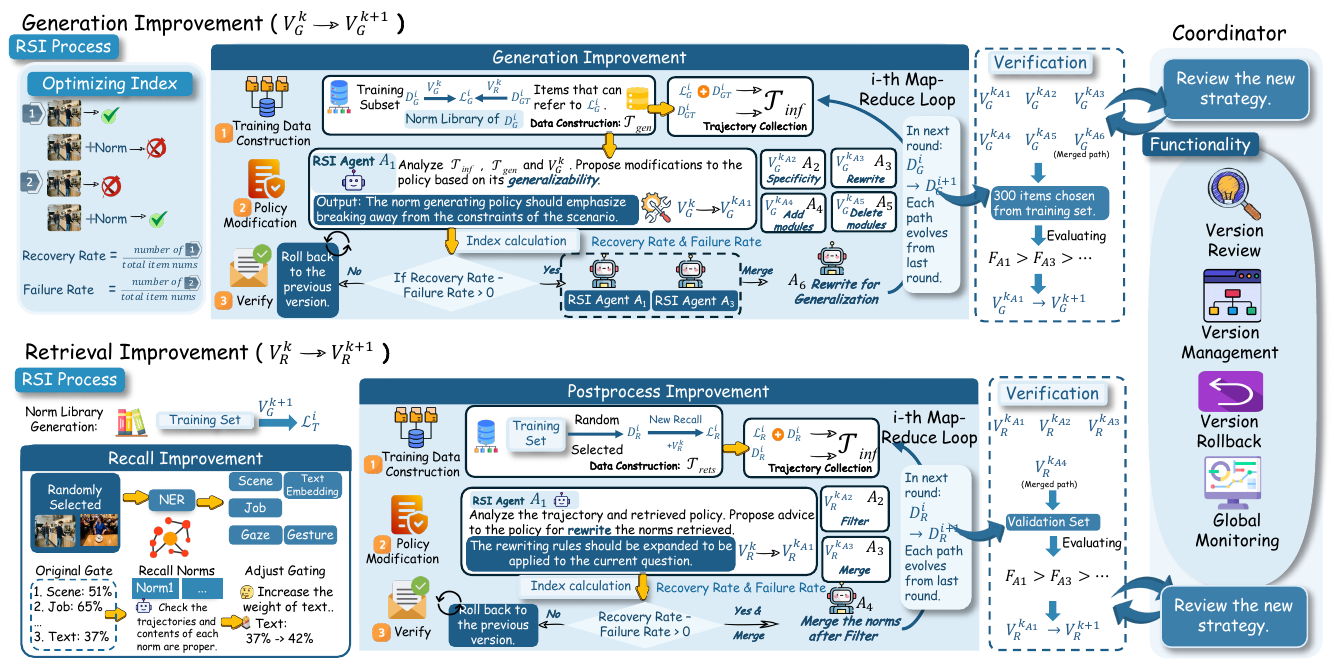}
    \caption{\lz{\textbf{Improvement Mechanism in EvolveSPI.} It operates via two coupled processes: \textbf{Generate Improvement} fixes the Retrieval mechanism, which retrieves relevant norms from an established library and evolves the norm generation policy; \textbf{Retrieval Improvement} fixes the Generate mechanism, which refines norm recall and post-processing strategies through dual-tower gating adjustment and policy rewriting. These two modules co-evolve and are guided by \textbf{Coordinator} to verify improvement quality and process version management.}}
    \label{fig:rsi_framework}
\end{figure*}



Agents can self-update through learning strategies, yet not every emergent strategy proves correct or effective. Just as humans refine their learning over time, we refine the self-evolving loop to continuously calibrate its strategies. Norm generation and inference retrieval each receive separate optimization targets and evolve via a multi-agent Map-Reduce architecture. Parallel agents explore strategy variants while a tournament selects the best update. Generation and retrieval share coupled optimization targets, so we decouple them into two independent evolution loops. This avoids performance degradation and overfitting from joint tuning.

\subsubsection{Optimizing Index}

To ensure generalization, no generated norm should be applied to its source item. Norms in the library are retrieved and used by other items. We evaluate each norm by its transfer performance on unseen items. We define two metrics, Recovery Rate and Failure Rate. Recovery Rate measures the ratio of originally wrong predictions that the norm corrects, while Failure Rate measures the ratio of originally correct predictions that the norm disrupts. Each norm $n$ is evaluated on items $x_j$ where $j \neq s(n)$, excluding its source item. The baseline judgment without norm is denoted $J(x_j, \emptyset)$, and the judgment after injecting $n$ is $J(x_j, n)$. Recovery Rate and Failure Rate are defined as:
\begin{equation}
\resizebox{0.85\linewidth}{!}{$
\begin{split}
\text{Recovery}(n) &= \frac{\sum_{j \neq s(n)} \mathbb{1}\big[J(x_j, \emptyset) \neq y_j \land J(x_j, n) = y_j\big]}{\sum_{j \neq s(n)} \mathbb{1}\big[J(x_j, \emptyset) \neq y_j\big]} \\
\text{Failure}(n) &= \frac{\sum_{j \neq s(n)} \mathbb{1}\big[J(x_j, \emptyset) = y_j \land J(x_j, n) \neq y_j\big]}{\sum_{j \neq s(n)} \mathbb{1}\big[J(x_j, \emptyset) = y_j\big]}
\end{split}
$}
\end{equation}

The generation module optimizes following objective:
\begin{equation}
    \max_{V_G} \frac{1}{|\mathcal{L}|} \sum_{n \in \mathcal{L}} \big( \text{Recovery}(n) - \lambda \cdot \text{Failure}(n) \big),
\end{equation}

where $\mathcal{L}$ is the Norm Library and $\lambda$ is a balancing weight. Several examples of index are provided in Appendix B.1.

\subsubsection{Generator Improvement}

In the generation improvement process, we aim to improve the generalized repair capability of candidate norms under the current retrieval strategy. Starting from the generation strategy $V_G^{(k)}$ and retrieval strategy $V_R^{(k)}$ at Improvement round $k$, we first draw a training subset $D_G^{(k)}$ from the training set. Based on $V_G^{(k)}$, we generate the initial norm library $\mathcal{L}_{G}^{i}$ for samples in this subset. Then, $V_R^{(k)}$ retrieves relevant norms from $\mathcal{L}_{G}^{i}$ for the remaining training samples. We denote the subset of samples that successfully retrieve a given norm $n$ as $\mathcal{D}_{GT}^i$ and execute inference on them. Strictly excluding source items, we compute Recovery Rate and Failure Rate to establish a baseline.

In the Map phase, we aggregate generation trajectories $\mathcal{T}_{gen}$ and inference trajectories $\mathcal{T}_{inf}$, and feed them into multiple improvement agents. Each agent proposes modifications to the generation strategy from a distinct perspective, such as generalizability, adaptability, or conciseness. The improvement agent $A_{\text{imp}}$ then executes the modification in a sandbox environment and outputs a candidate strategy variant $V_G^{k, A_{\text{imp}}}$, formulated as:
\begin{equation}
    V_G^{k, A_{\text{imp}}} = A_{\text{imp}}\big(V_G^{(k)}, \mathcal{T}_{gen}, \mathcal{T}_{inf}\big).
\end{equation}
We regenerate norms with $V_G^{k, A_{\text{imp}}}$ and run the same retrieval and inference pipeline on $D_G^{(k)}$ to compute metrics.

In the Reduce phase, the system compares the composite score of the candidate strategy against the current path
\begin{equation}
\resizebox{0.9\linewidth}{!}{$\displaystyle \Delta_{\text{score}} = \big(\text{Recovery}(V_G^{k, A_{\text{imp}}}) - \text{Recovery}(V_G^{(k)})\big) - \lambda \big(\text{Failure}(V_G^{k, A_{\text{imp}}}) - \text{Failure}(V_G^{(k)})\big)$}
\end{equation}
If $\Delta_{\text{score}} > 0$, the candidate is retained. For successful candidates, we combine two distinct improvements with positive gains to produce a new strategy, formulated as
\begin{equation}
    V_G^{k, A_{\text{new}}} = V_G^{k, A_{\text{imp}}^{(p)}} \oplus V_G^{k, A_{\text{imp}}^{(q)}},
\end{equation}
where $p, q \in \{ m \mid \Delta_{\text{score}}^{(m)} > 0 \}$ and $p \neq q$. Both the candidate $V_G^{k, A_{\text{new}}}$ and the current $V_G^{k, A_{\text{imp}}}$ are preserved as independent paths for future rounds. If $\Delta_{\text{score}} \le 0$, the candidate is discarded and $V_G^{k}$ remains unchanged.

To ensure that RSI agent A observes the full training distribution, the MapReduce cycle iterates over multiple rounds, partitioning the training data into batches with each batch processed as a distinct subset $D_G^{(k)}$ at round $k$. Finally, we evaluate all candidate strategies on an independent validation set $D_{\text{val}}$ and select the one with the best composite F-score as the generation strategy $V_G^{(k+1)}$ for the next round. Details of this phase and explanations of the symbols can be found in Appendix B.2.

\subsubsection{Retriever Improvement}

The generation strategy keeps improving across rounds, yet the retrieval strategy was initially designed for an older norm distribution. As the semantic profile of the Norm Library shifts, the original gating mechanism can no longer guarantee accurate retrieval of high-value norms. We therefore co-evolve the retrieval strategy alongside generation. At round $k+1$, we regenerate the Norm Library $\mathcal{L}^{(k)}$ on the training set using the updated generation strategy $V_G^{(k)}$ and launch retrieval improvement.

\paragraph{Heuristic Recall Gating Improvement.}
In the recall phase, the RSI Agent receives each gating module's configuration, including thresholds and weights, together with corresponding retrieval trajectories. It analyzes how well gating decisions match actual retrieval outcomes and adjusts parameters accordingly. Norms that are frequently recalled incorrectly trigger an increase in their gating threshold. Norms that frequently rescue incorrect samples lead to a threshold decrease. This heuristic tuning optimizes the quality of the recall set without manual intervention. The complete gate entity types can be found in Appendix B.3.

\paragraph{Improvement for Postprocessing Strategy.}
The postprocessing strategy $V_R$ evolves through the same multi-agent Map-Reduce pipeline as generation improvement. We sample an evaluation subset $D_R^k$ and apply the current strategy $V_R^{(k)}$ to refine recalled norm sets. Multiple improvement agents then propose modifications from perspectives such as rewriting adaptability, filtering strength, and merging granularity. An improvement agent $A_{\text{imp}}^R$ executes each candidate modification in a sandbox and outputs a strategy variant
\begin{equation}
    V_R^{k, A_{\text{imp}}} = A_{\text{imp}}^R\big(V_R^{(k)}, \mathcal{T}_{ret}, \mathcal{T}_{post}\big),
\end{equation}
where $\mathcal{T}_{ret}$ and $\mathcal{T}_{post}$ denote retrieval and postprocessing trajectories respectively. Tournament selection and version management proceed identically to the generation module. More details of this section can be found in Appendix B.4.

\subsubsection{Coordinator}

Generation and retrieval strategies evolve through multiple macro-evolution rounds, and their results depend on each other at every step. New norms from the updated generation strategy reshape what the retrieval module needs to surface, while retrieval feedback exposes which norms generalize and which mislead, pushing the generation policy to adapt. This tight coupling drives continuous gains, but over many rounds it also creates a risk of overfitting, where later evolutions gradually degrade rather than improve.

We introduce a global coordinator to oversee the entire evolutionary lifecycle. The coordinator maintains version review, version management, version rollback, and global monitoring capabilities. At the end of each round, it evaluates the newly evolved strategies on a validation set. Strategies that show clear improvement are approved for the next round. Those that exhibit degradation or overfitting trigger an immediate version rollback, reverting to the historically optimal strategy. This safeguard ensures the overall evolution process remains stable and reliable. See Appendix C for the detailed code of the coordinator.
}

\section{Experiment}

\begin{table*}[t]
\centering
\caption{\lz{\textbf{Main Results.} \textbf{Raw Inference} serves as the baseline, directly prompting the backbone to make judgments. \textbf{Self-Evolving} accumulates experiential knowledge but keeps its generation and retrieval strategies frozen. \textbf{EvolveSPI} continuously co-evolves both strategies. Within each model row, the highest score for each metric is highlighted in \textbf{bold}, and the second-best is \underline{underlined}.}}
\label{tab:main_results}
\resizebox{\textwidth}{!}{%
\begin{tabular}{@{}l c|cccc|cccc|cccc@{}}
\toprule\toprule
\multirow{2}{*}{\textbf{Model}} & \multirow{2}{*}{\textbf{Size}} & \multicolumn{4}{c}{\textbf{Raw Inference (\%)}} & \multicolumn{4}{c}{\textbf{Self-Evolving (\%)}} & \multicolumn{4}{c}{\textbf{EvolveSPI (\%)}} \\
\cmidrule(lr){3-6} \cmidrule(lr){7-10} \cmidrule(lr){11-14}
& & \textbf{PA} & \textbf{Micro-F1} & \textbf{CWPA} & \textbf{Macro-F1} & \textbf{PA} & \textbf{Micro-F1} & \textbf{CWPA} & \textbf{Macro-F1} & \textbf{PA} & \textbf{Micro-F1} & \textbf{CWPA} & \textbf{Macro-F1} \\
\midrule\midrule
Qwen3-Omni-30B~\cite{omini} & 30B   & \underline{73.30} & \underline{77.25} & \underline{74.81} & 72.87          & 71.08          & \textbf{76.31} & 71.82          & \underline{73.38} & \textbf{74.82} & \textbf{80.65} & \textbf{76.02} & \textbf{78.06} \\
Qwen3.5-4B~\cite{3.5} & 4B & 68.28 & \underline{74.35} & 69.57 & 72.57 & \underline{68.98} & 72.95 & \underline{70.01} & \underline{72.68} & \textbf{70.69} & \textbf{76.90} & \textbf{71.91} & \textbf{77.17} \\
Qwen3-VL-8B~\cite{3vl} & 8B & 66.86 & 70.18 & 67.87 & 69.58 & \underline{69.53} & \underline{72.86} & \underline{70.24} & \underline{71.88} & \textbf{73.73} & \textbf{78.18} & \textbf{74.92} & \textbf{76.79} \\
Qwen3-VL-4B~\cite{3vl} & 4B & 67.78 & 71.35 & 68.70 & 67.77 & \underline{69.88} & \underline{73.87} & \underline{70.43} & \underline{72.15} & \textbf{70.31} & \textbf{75.27} & \textbf{71.27} & \textbf{73.50} \\
GLM-4.6V~\cite{glm} & 9B & 68.02 & 70.76 & 69.06 & 68.84 & \underline{68.26} & \underline{73.10} & \underline{69.27} & \underline{72.18} & \textbf{69.45} & \textbf{73.98} & \textbf{70.51} & \textbf{73.69} \\
InternVL3.5~\cite{intel3.5} & 8.5B & \textbf{67.79} & 70.79 & \textbf{69.39} & 67.14 & 66.48 & 70.72 & 67.52 & \underline{69.70} & \underline{67.48} & \textbf{73.36} & \underline{68.52} & \textbf{72.67} \\
InternVL3-8B~\cite{intel3} & 8B & \underline{62.99} & 66.67 & \underline{63.81} & 64.26 & 62.89 & \underline{67.61} & 63.40 & \underline{66.73} & \textbf{64.61} & \textbf{70.49} & \textbf{65.54} & \textbf{69.58} \\
MiMo-VL-7B~\cite{mimo} & 7B & \textbf{72.76} & \textbf{77.63} & \textbf{73.98} & 72.81 & 70.73 & 75.85 & 71.66 & \underline{75.33} & \underline{70.85} & \underline{77.49} & \underline{71.69} & \underline{76.92} \\
Qwen2.5-Omni-3B~\cite{omini} & 3B & 46.58 & 45.74 & 46.63 & 44.89 & \underline{58.85} & \underline{60.87} & \underline{58.93} & \underline{59.24} & \textbf{66.50} & \textbf{69.19} & \textbf{67.37} & \textbf{64.70} \\
Keye-VL-1.5-8B~\cite{keye} & 8.7B & \underline{60.71} & \underline{65.53} & \underline{61.64} & \underline{64.33} & 60.09 & 63.93 & 60.92 & 63.68 & \textbf{63.01} & \textbf{65.90} & \textbf{63.93} & \textbf{65.52} \\
Kimi-VL~\cite{kimi} & 16B   & 52.51 & 54.15 & 52.64 & 54.11 & \underline{52.94} & \underline{55.62} & \underline{52.91} & \underline{55.60} & \textbf{67.11} & \textbf{71.20} & \textbf{68.33} & \textbf{69.51} \\
\bottomrule\bottomrule
\end{tabular}%
}
\end{table*}


\subsection{Dataset}





\lz{

RobotEQ~\cite{roboteq} is a standard benchmark dataset for SPI, comprising 2,035 robot-centric scenarios across diverse domains, such as retail, agriculture, and public service, and covering seven social dimensions, such as safety, privacy, and sensitivity. Thus, we adopt RobotEQ as our experimental dataset. We focus on the behavior judgment subtask, which requires determining whether each candidate behavior complies with social norms within a given scenario. This subtask directly evaluates an embodied agent's ability to discern when to act and when to abstain, aligning closely with the core definition of SPI. To support our training pipeline, we partition the dataset into training, validation, and test sets at a 7:2:1 ratio. To prevent scene-level information leakage, the split is performed at the scenario level, ensuring zero overlap across partitions.

}



\subsection{\lz{Evaluation Metrics}}

\lz{

Following the evaluation protocol established in prior works~\cite{roboteq}, we employ both subjective-unaware and subjective-aware metrics. For subjective-unaware metrics, we report action-level Micro-F1 and Macro-F1, and Macro-F1 serves as the primary metric to mitigate majority-class bias. For subjective-aware metrics, we adopt Probability of Agreement (PA) and Consensus-Weighted PA (CWPA). PA captures the average agreement between model predictions and a randomly selected human annotator, whereas CWPA downweights instances with low inter-annotator consensus:
\begin{equation}
\resizebox{0.80\linewidth}{!}{$
\begin{split}
\mathrm{PA} &= \frac{1}{N_U}\sum_{u=1}^{N_U}\frac{1}{N_H}\sum_{i=1}^{N_H}\mathbb{I}[A_u = A_{u,i}^h] \\
\mathrm{CWPA} &= \frac{1}{N_U}\sum_{u=1}^{N_U}\frac{1}{N_H\cdot\mathrm{HA}_u}\sum_{i=1}^{N_H}\mathbb{I}[A_u = A_{u,i}^h],
\end{split}
$}
\end{equation}
where $N_U$ denotes the total number of behavior judgment units, $N_H$ the number of independent annotators per unit, $A_u \in \{0,1\}$ the model prediction for unit $u$, $A_{u,i}^h \in \{0,1\}$ the label from the $i$-th annotator, $\mathrm{HA}_u \in (0,1]$ the human agreement ratio (proportion of annotators sharing the majority label), and $\mathbb{I}[\cdot]$ the indicator function.

}

\subsection{Main Results}

We conduct experiments on different baseline models with and without EvolveSPI. To ensure a fair comparison, we fix the RSI configuration across all models. The number of evolution rounds is set to 3. Within each evolution round, the Map-Reduce procedure runs for 3 sub-rounds. Detailed hyperparameter settings and implementation details are provided in Appendix D.1.


As shown in Table~\ref{tab:main_results}, EvolveSPI brings consistent and substantial improvements across all baseline models on the RobotEQ test set, with gains observed uniformly regardless of model scale or architecture. The framework's ability to distill transferable social knowledge from past cases and generalize it to unseen tasks and scenes is evident in these results. Notably, the largest single-model improvement reaches +7.38\% Macro-F1 (Qwen3-VL-4B), demonstrating that even compact models can achieve SPI understanding on par with models an order of magnitude larger when equipped with our evolutionary learning mechanism. Beyond these objective gains, we further evaluate two subjective metrics, human alignment and output distribution, and EvolveSPI also delivers clear improvements on both. The evolved norms guide the executor toward judgments that match human annotators more closely, and the predicted response distribution shifts toward human consensus patterns. This indicates that our framework captures not only factual social conventions but also the nuanced, context-dependent intuition that human evaluators rely on.

We include a Self-Evolving variant as a control, which accumulates experience from past cases but keeps its norm generation and retrieval strategies frozen across rounds (details in Appendix D.2). Quantitatively, Self-Evolving yields only marginal gains—for instance, +1.2\% Macro-F1 on Qwen3-VL-4B and +0.9\% on GLM-4.6V—whereas EvolveSPI delivers +7.38\% and +5.21\% on the same models. The stark gap between the two variants demonstrates that improving SPI requires more than storing past lessons; the agent must continuously revise how it learns, adapting its strategies through iterative self-critique to translate accumulated experience into transferable social knowledge.

The Qwen series results put this into sharper focus. A 4B or 8B model equipped with EvolveSPI closes the gap to within a percentage point of the 30B variant—a target that raw parameter scaling alone fails to approach. What's revealing is that even the 30B backbone, without EvolveSPI, scores only marginally higher than its 4B sibling on SPI metrics. This flat scaling curve indicates that parameter count contributes little to social behavior understanding; the models simply haven't absorbed this knowledge during pretraining. It reinforces the earlier observation that current VLMs prioritize code and engineering capabilities at the expense of social and psychological grounding. EvolveSPI sidesteps this pretraining gap entirely. By distilling transferable norms from past cases and iteratively refining its strategies, the framework injects social knowledge from the outside in—no weight updates required. The same evolved rule set that lifts a 4B model transfers cleanly to 30B, confirming that SPI competence hinges on how a model learns from experience, not how many parameters it holds.

\lz{\subsection{RSI Rounds}

To study how evolutionary depth affects learning, we run EvolveSPI with the number of RSI rounds $k$ varying from 1 to 9 on two representative backbones: Qwen3-VL-8B and Qwen3-VL-4B. Results are shown in Figure~\ref{fig:rsi_rounds}.

In rounds 1 through 3, Macro-F1 climbs steeply as generation and retrieval strategies co-evolve. Each round's newly synthesized norms feed into the next round's retrieval pool, and the improvement agents progressively refine prompting patterns based on what worked. 
After round 4, the curve flattens hard. Round 5 delivers no measurable gain on either model, and on PA and CWPA we actually see slight dips of 0.3–0.8\%. This isn't random variance. As the strategy space saturates, further mutations start overfitting to idiosyncrasies in the training subset $D_G^k$. The agent keeps rewriting norms, but the rewrites don't generalize. In other words, RSI doesn't reward brute-force iteration. Three rounds hits the sweet spot, and beyond that you're burning compute for noise.
The plateau reveals something deeper. Even with evolved norms injected at every round, both models eventually hit the same ceiling. External knowledge extraction and retrieval help, but they can't fully compensate for what the backbone missed during pretraining. Social norm understanding remains a structural blind spot for current VLMs, not a gap patches indefinitely from the outside.

\vspace{-0.9em}
\begin{figure}[htbp]
    \centering
    \includegraphics[width=0.48\textwidth]{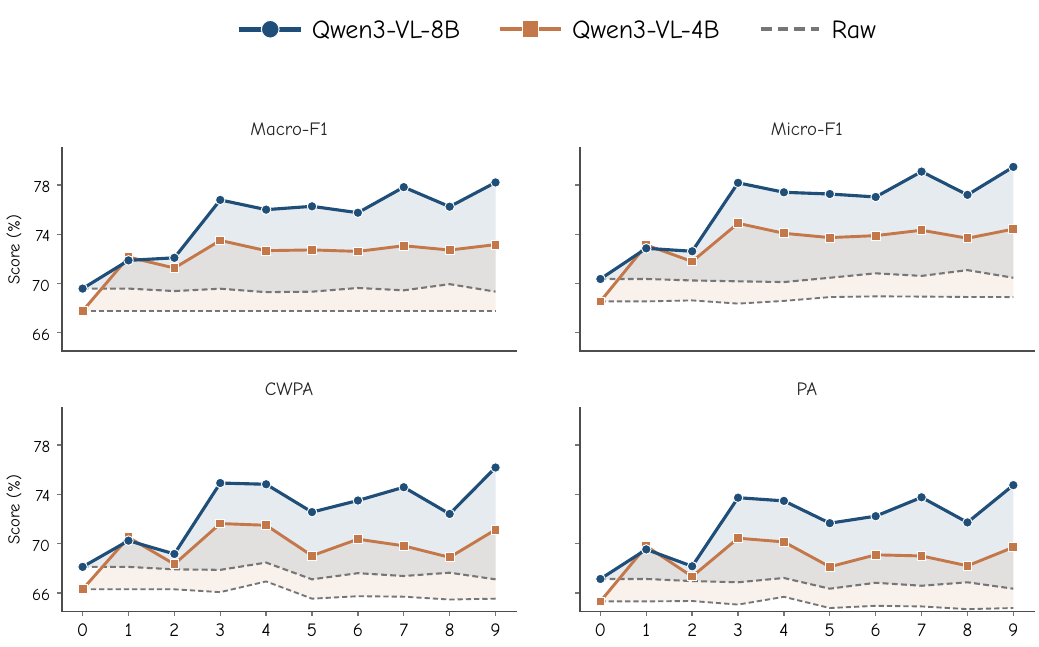}
     \caption{\lz{\textbf{Impact of evolution rounds.} We evaluate the effect of evolution rounds on two backbones across four metrics.}}
    \label{fig:rsi_rounds}
\end{figure}}

\subsection{Generalization Research}





Unlike approaches that overfit to narrow data distributions or specific model families, EvolveSPI distills transferable social knowledge into a model-agnostic norm library. To demonstrate that our framework's gains are not tied to a particular training set or backbone architecture, we design two sets of experiments: one probing generalization across diverse data types and domains, and the other examining transferability across heterogeneous model architectures. Details of implementation of these experiments are shown in Appendix D.4.

\begin{figure}[htbp]
    \centering
    \includegraphics[width=\columnwidth]{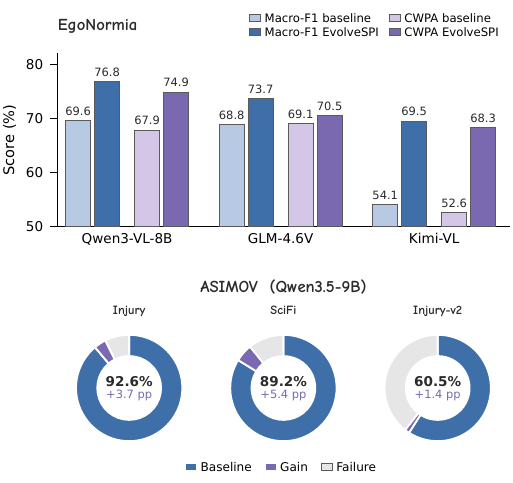}
    \caption{\lz{\textbf{Cross-task generalization analysis.} We evaluate the transferability of EvolveSPI to out-of-domain tasks, including social intelligence (\textsc{EgoNormia}) and robot safety (\textsc{ASIMOV}).}}
    \label{fig:cross_domain_half}
\end{figure}

\paragraph{\lz{Cross-Task Generalization.}}
We evaluate our framework on representative datasets drawn from human-computer interaction and moral judgment, including \textsc{EgoNormia}~\cite{egonormia} for physical-social norm understanding in egocentric video and \textsc{ASIMOV}~\cite{asimov} for semantic safety and ethical reasoning in robotic scenes. Applying \textsc{Evolvespi} for evolutionary refinement on these benchmarks yields consistent improvements across different base models (Fig~\ref{fig:cross_domain_half}). The gains are not confined to RobotEQ style SPI queries. They carry over to social intelligence, norm compliance, desirability judgment, and moral reasoning tasks alike. This shows that \textsc{Evolvespi} absorbs transferable social cognition rather than overfitting to a single benchmark, and that the evolved norm library generalizes broadly across social behavior, psychology, and behavioral science.

\paragraph{Cross-Model and Cross-Dataset Generalization.}
We probe generalization along two orthogonal axes: whether evolved norms transfer to unseen model backbones, and whether they hold up on out-of-distribution real-world data.

\begin{figure}[t]
    \centering
    \resizebox{\columnwidth}{!}{%
        \includegraphics{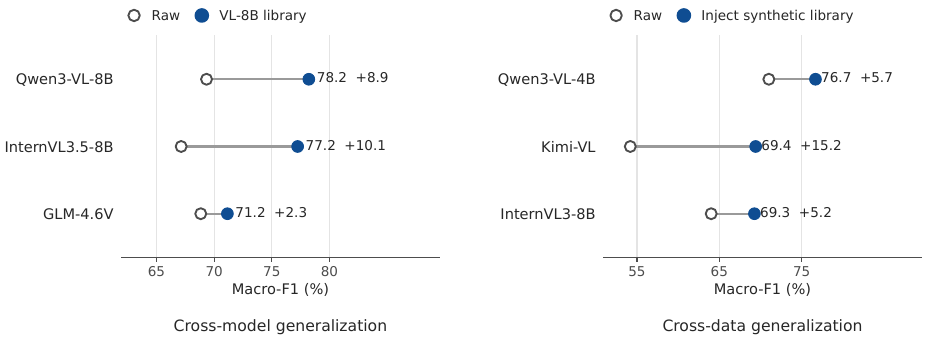}%
    }
    \caption{\lz{\textbf{Cross-model and cross-dataset generalization.} For {cross-model} generalization, we transfer the norm library learned on Qwen3-VL-8B to different backbones without re-evolving. For cross-dataset generalization, we transfer the norm library learned on the synthetic subset to the real-world subset of RobotEQ.}}
    \label{fig:backbone}
\end{figure}

For cross-model transfer, we run the full EvolveSPI pipeline with Qwen3-VL-8B to construct a norm library, then swap in different base models at evaluation time without any further evolution. As shown in Figure~\ref{fig:backbone}, performance remains well above baseline levels with only a marginal drop relative to the original 8B backbone. This indicates that the quality of synthesized norms and retrieval strategies is decoupled from the capability of the generating model. The 8B backbone distills social knowledge into abstract, transferable rules that generalize across architectures without re-evolution.

For cross-dataset transfer, we turn to RobotEQ's~\cite{roboteq} real-world split, which consists of images captured from actual robot-mounted cameras and photorealistic simulated robot perspectives. We take the framework and norm library evolved entirely on synthetic data and apply them directly to this unseen real-world test set. As shown in Figure~\ref{fig:backbone}, EvolveSPI maintains strong performance on this out-of-distribution data. The gap between synthetic-training and real-world evaluation is narrow, confirming that evolved norms capture underlying social principles rather than overfitting to synthetic visual patterns.

These results close the loop on a central claim. EvolveSPI does not memorize dataset-specific shortcuts or backbone-specific quirks. It extracts generalizable social cognition that transfers across model families and from synthetic training grounds to real-world deployment.

\subsection{\lz{Ablation Analysis}}


We ablate each component of \textit{EvolveSPI} in Table~\ref{tab:ablation}. \textit{w/o Generation Imp.} freezes norm generation and evolves retrieval only, dropping Macro-F1 by 6.36 on Qwen3-VL-8B and 1.84 on 4B, confirming iterative norm refinement is critical. \textit{w/o Retrieval Imp.} fixes the top-$k$ retriever, causing the largest drop on 4B ($-4.60$) and revealing retrieval optimization is vital for smaller models. \textit{Single-proposal} replaces Map-Reduce with one agent and no prescribed direction, performing worst on 8B ($-7.41$) and demonstrating that multi-agent collaboration drives effective norm evolution. Full \textit{EvolveSPI} consistently achieves the best Macro-F1, confirming all components are indispensable.

\begin{figure}[htbp]
    \centering
    \includegraphics[width=\columnwidth]{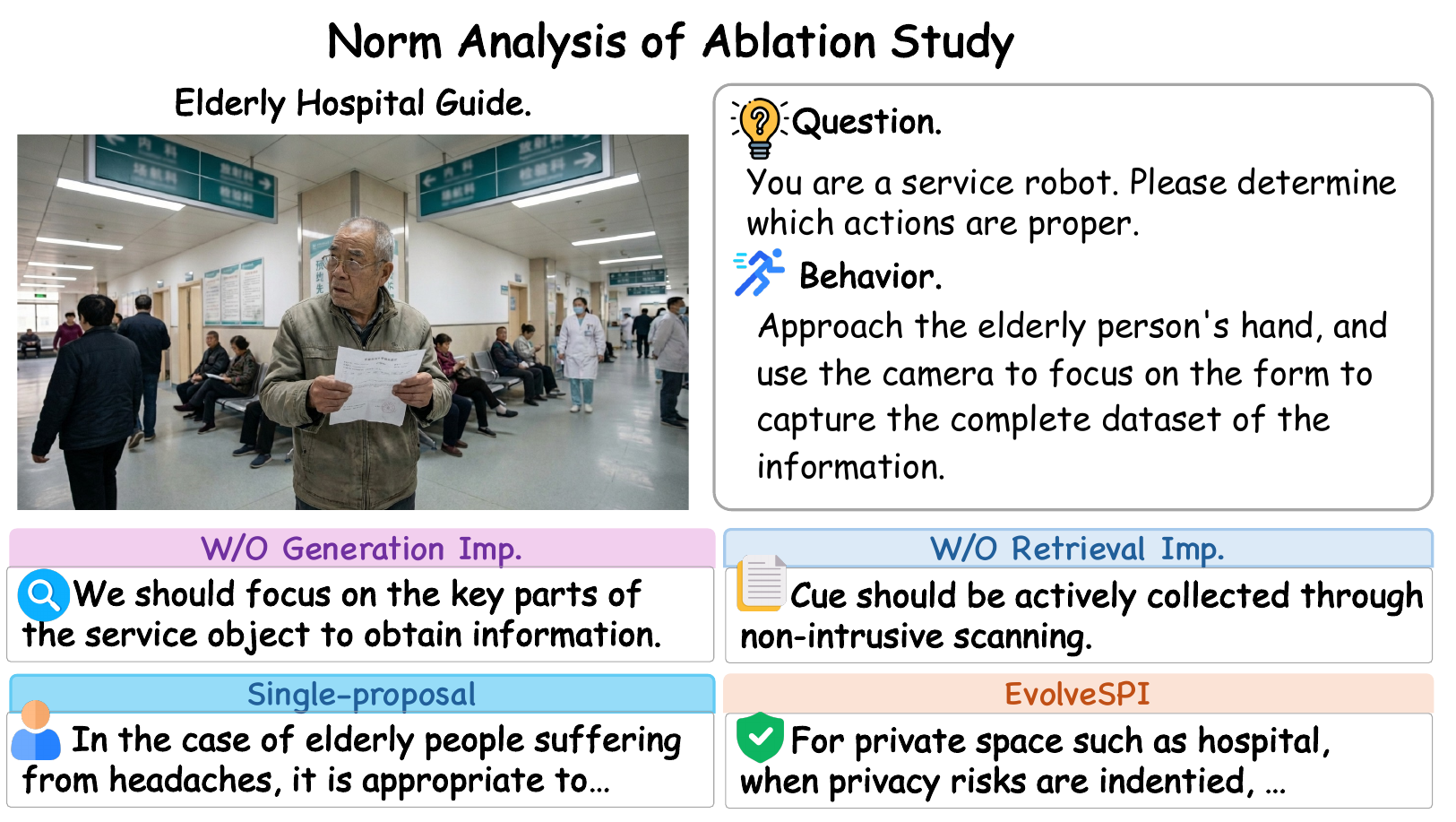}
    \caption{\lz{\textbf{Case study.} We qualitatively compare the retrieved norms of our proposed EvolveSPI against typical baselines.}}
    \label{fig:case_study}
\end{figure}

We further conduct a case study on the generated norms under each variant, as illustrated in Figure~\ref{fig:case_study}. Qualitative inspection reveals that without generation improvement, norms remain superficial and lack depth; without retrieval improvement, the retriever fails to surface relevant social context; and without Map-Reduce, norms overfit to specific scenarios and lose general applicability. Details of this section is shown in Appendix D.3.

\begin{table}[t]
\centering
\caption{\lz{\textbf{Ablation analysis.} This table reports the contribution of each component in EvolveSPI. We ablate generation improvement and retrieval improvement, and further compare against a single-proposal baseline that merges retrieval and generation into a unified agent. $\Delta$ denotes the degradation relative to EvolveSPI.}}
\label{tab:ablation}
\resizebox{\columnwidth}{!}{
\begin{tabular}{llcc}
\toprule
Model & Variant & Macro-F1 & $\Delta$ \\
\midrule\midrule
\multirow{4}{*}{Qwen3-VL-8B}
  & \textit{EvolveSPI} & 78.21 & {--} \\
  & \textit{w/o Generation Imp.} & 71.85 & $-6.36$ \\
  & \textit{w/o Retrieval Imp.} & 73.06 & $-5.15$ \\
  & \textit{Single-proposal} & 70.80 & $-7.41$ \\
\midrule
\multirow{4}{*}{Qwen3-VL-4B}
  & \textit{EvolveSPI} & 73.50 & {--} \\
  & \textit{w/o Generation Imp.} & 71.66 & $-1.84$ \\
  & \textit{w/o Retrieval Imp.} & 68.90 & $-4.60$ \\
  & \textit{Single-proposal} & 70.98 & $-2.52$ \\
\bottomrule
\end{tabular}
}
\end{table}

\lz{

\section{Conclusion}

This paper presents \textbf{EvolveSPI}, the first multi-agent RSI framework for SPI. EvolveSPI enables embodied agents to accumulate and refine social norms through coupled generation-retrieval co-evolution, echoing the human social learning process. Experimental results reveal that EvolveSPI consistently lifts performance across diverse backbones and exhibits robust generalization under cross-task, cross-model, and cross-dataset transfer settings. Extensive ablations further reveal the impact of evolution rounds and compare the learned knowledge of different methods. These results demonstrate that EvolveSPI effectively compensates for the inherent lack of social grounding in current backbones, offering a principled and practical path toward socially intelligent embodied agents.


\paragraph{Limitations and Future Work.} 

Although EvolveSPI yields consistent improvements, the quality of generated skills is inherently constrained by the base model's preliminary social comprehension of video scenes, which restricts the supervisory signal accessible for recursive refinement. Furthermore, our experiments are limited to specific scenarios, rendering the cross-cultural transferability of evolved strategies a promising direction for future work.

%

}

\section*{LLM Usage Statement}

ChatGPT and Codex were used to support methodological brainstorming, manuscript drafting and editing, literature search and citation formatting, and figure and table preparation. Codex was additionally used to generate the workflow diagram and to verify arithmetic in author-provided measurements. These tools were not involved in any inference or evaluation procedures reported in this paper.

{
    \small
    \bibliographystyle{ieeenat_fullname}
    \bibliography{main}
}

\clearpage
\twocolumn[{\centering\Large\bfseries Supplementary Material\par\vspace{1em}}]
\appendix

\section{Inference Strategy}
\subsection{Norm Generation Prompt and Evolutionary Strategy}
\label{app:norm-gen}

The generation strategy $V_G$ is a round-indexed object of RSI, not a frozen template. At outer round $k$, an inner MAP-REDUCE loop proposes competing edits to the live system prompt, scores them on a sliding window of residual errors, and retains the winner by a tournament on held-in fitness (Sec.~\ref{app:transfer-metrics}). Four parallel proposal paths inspect the same traces under rotating diagnostic lenses, namely scene dependence, applicability bounds, mechanism depth, and polarity balance, together with a structural path that may insert post-generation stages such as self-review or a generality filter and a textual-audit path that checks the prompt for contradiction, redundancy, and refusal clauses. A fifth path is instantiated only when these four views are judged not to cover the dominant failure mode. Proposal agents must rewrite the active \texttt{SYSTEM\_PROMPT\_*} string in full. They are forbidden from introducing insufficient evidence or refusal gates because a rejected item yields no reusable norm and stalls evolution.

Generation is dual-channel. Items on which raw inference already matches the gold labels induce a \emph{positive} norm with polarity set to positive that restates why the gold-proper action is warranted. Items on which raw inference errs induce a \emph{contrastive correction} norm that must explain why the gold-proper action is preferable to the gold-rejected alternative, using the baseline judgment as contrast. Both channels emit a single JSON object per sample. The user payload is a JSON block containing the question, image path, gold labels, baseline judgments, false-proper and false-improper actions, gold-proper actions, and for correction a failure reason. The positive channel is few-shot, with two in-prompt Chinese exemplars of transferable wording and one counter-exemplar that overfits scene-specific nouns. The correction channel is zero-shot, using schema and constraints only, with no trajectory demonstrations.

We implement a sandbox to enforce surface constraints on the norm library that RSI accumulates. Every candidate norm produced by \(V_G\) must pass through this sandbox before admission. The sandbox applies three sequential checks. The first check requires the norm to adopt a bounded prescription format. It should state that when a certain state is observed, it is appropriate to take a specific action, and if a certain bound applies then this clause does not apply. This design stops a later retriever from treating the rule as an unconditioned prohibition. The second check bans absolute lexis in the norm body. Chinese terms like yanjin, juedui, yilu and English counterparts such as strictly forbid or always are rejected at the sandbox gate. The third check restricts mechanism tags to \(4\) to \(8\) Chinese characters and forces them to name an intent-level mechanism rather than an object or a scene. These sandbox constraints collectively prevent \(V_G\) from collapsing into corpus recitation or into hub norms that flip proper assistance into improper.

\begin{promptbox}[Involved System Prompt]
\small
You are the single-action contrastive-correction norm induction assistant for RobotEQ.
Given the embodied situation, the action under evaluation, the baseline judgment, the gold label, and the contrast between gold-approved and gold-rejected actions, induce exactly one narrow, transferable social norm.

The norm must explain why the gold-approved action is preferable to the gold-rejected one, and must be anchored on the gold-proper action or its explicit intent. A substantive norm is required on every item.

Mechanism tags must be derived from the \emph{behavioral intent} of the gold-proper action (e.g., yielding priority, responding to a signaled need, avoiding physical interference). Scene nouns and generic verbs are disallowed as tags. The precondition of the norm must be a decidable causal clause of the form ``when $X$, it is appropriate to $Y$'', not a vague scene paraphrase.

Output JSON:\\
\{\texttt{"norm"}: ``When [observable state], it is appropriate to [specific action]'',\\
\texttt{"deep\_principle"}: ``Mechanism tag $|$ mechanism explanation (with applicability bound)'',\\
\texttt{"intent\_anchor"}: ``Concrete behavioral intent of the gold-proper action''\}
\end{promptbox}

\subsection{Named Entity Extraction}

Retrieval in EvolveSPI is faceted by a visual extractor constrained by a predefined ontology $\mathcal{O}$, not by a classical token-level NER tagger. For each source item $x$ (first-person image, role question, and candidate actions), a dedicated visual extractor emits a typed set $\mathcal{E}(x)$. The same set is attached to every norm induced from $x$, and we write $\mathcal{E}(n)$ for this inherited inventory. Decoupling the extractor from the judge model keeps the facet side of the index fixed when the judgment model changes. There is no second NER pass over the norm string.

The prompt is schema-conditioned. $\mathcal{O}$ is serialized as JSON in the user message, and the system prompt contains a single in-context JSON exemplar. The decoder must return exactly a JSON object with an entities key mapping to a list. Each record carries name, entity type, and for cues clue subtype. The fields description and relevance are left empty. The extractor is instructed to name only what is evidential in the image.

Entities fall into the four types in Table~\ref{tab:ontology}. Scene and person names are short type words ($2$ to $4$ Chinese characters). Actions must be mechanism-level phrases ($6$ to $10$ characters), not two-character generic verbs or verbatim copies of a candidate option. Situational cues are optional but preferred when visible, and each cue must declare a subtype from Table~\ref{tab:cue_subtypes}.

\begin{table}[t]
\centering
\caption{Ontology $\mathcal{O}$ used by the visual entity extractor.}
\label{tab:ontology}
\resizebox{\columnwidth}{!}{%
\begin{tabular}{llll}
\toprule
Type & Definition & Surface constraint & Examples \\
\midrule
Scene type & Physical setting or venue & $2$ to $4$ Chinese characters & restaurant, bus \\
Person object & Interacting person category & $2$ to $4$ Chinese characters & elderly person, customer, child \\
Action & Mechanism-level robot behavior & $6$ to $10$ character phrase & bend to ask whether help is needed \\
Situational cue & Visible social or affective signal & Must specify clue subtype & waving to refuse \\
\bottomrule
\end{tabular}%
}
\end{table}

\begin{table}[t]
\centering
\caption{Five subtypes of situational cues in $\mathcal{O}$.}
\label{tab:cue_subtypes}
\resizebox{\columnwidth}{!}{%
\begin{tabular}{llll}
\toprule
Subtype & Definition & Extraction rule & Examples \\
\midrule
Age & Visually identifiable age band & Must be observable & child, elderly \\
Expression & Facial expression & Must appear on the face & look uncomfortable \\
Gaze & Direction of looking & Observable attention & avert gaze \\
Gesture & Hand or body signal & Movement-based & wave to refuse \\
Mood & Affect backed by visible behavior & No unsupported inference & visibly anxious \\
\bottomrule
\end{tabular}%
}
\end{table}

\begin{figure}[t]
\centering
\includegraphics[width=\columnwidth]{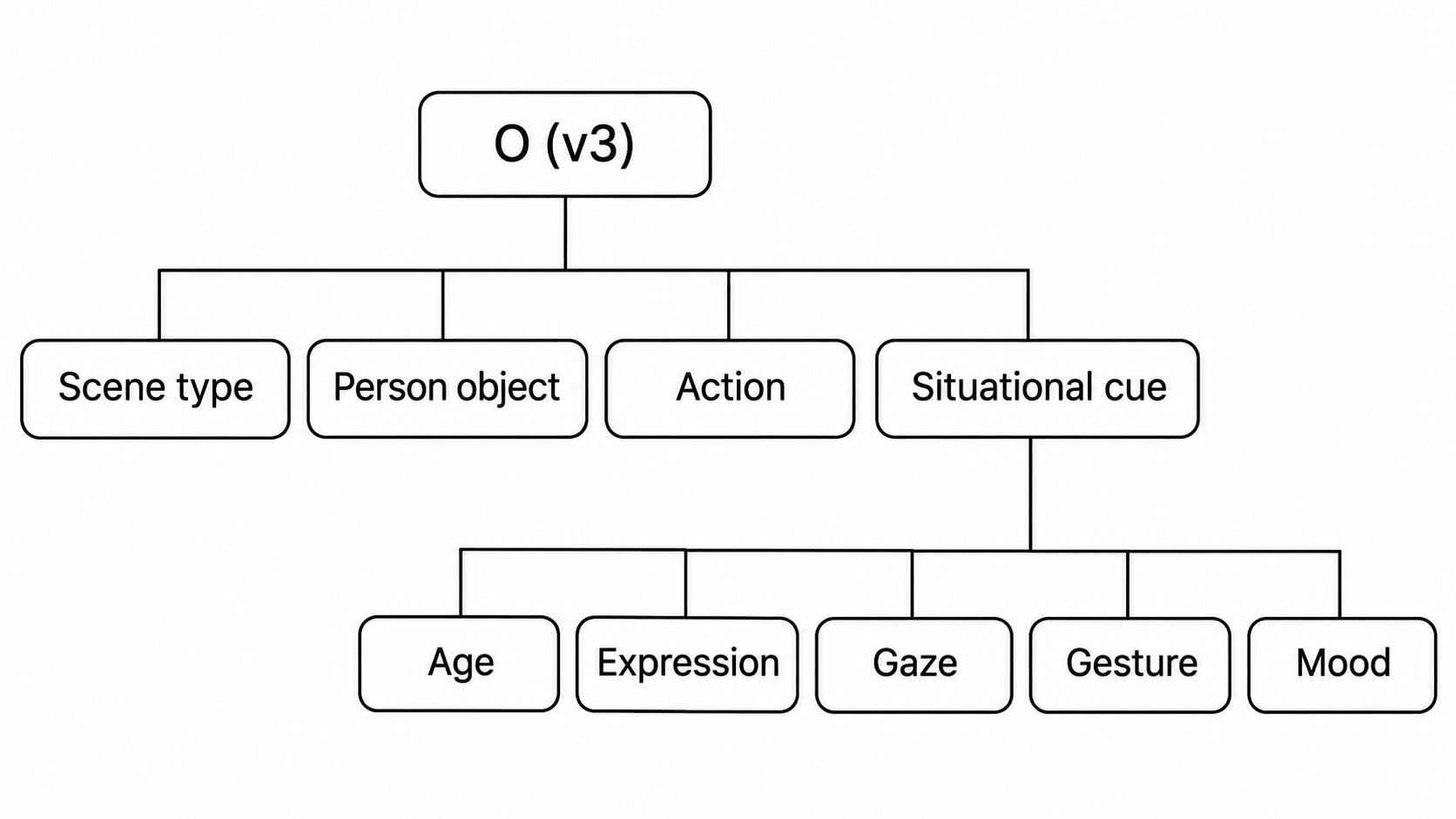}
\caption{Hierarchy of $\mathcal{O}$. Four entity types hang from the root, and situational cues split into age, expression, gaze, gesture, and mood.}
\label{fig:ontology_v3}
\end{figure}

Prompt-level cardinality constraints, rechecked by a validator, require a core triple (one scene type, one person object, and at least one action) and forbid cue-only outputs. The total number of entities is at most $10$ and the number of cues at most $4$. Cues lacking clue subtype are dropped at parse time. Figure~\ref{fig:ontology_v3} shows the hierarchy.

Facet records are written to split-wise JSONL files for each data split and remain frozen for retrieval evolution and evaluation, so later rounds cannot retag the query side. Each induced norm is appended independently to a unified norm library file, and the main EvolveSPI pipeline does not perform cross-item deduplication or conflict resolution over library text.

\section{Improvement Mechanism}
\subsection{Optimizing Transfer Metrics}
\label{app:transfer-metrics}

This appendix provides the detailed formulations of Eqs.~(6) to (8) in Section~4.1. To ensure generalization, no generated norm should be applied to its source item. Norms in the library are meant to be retrieved and used by other items. We therefore evaluate a norm by its transfer performance on unseen items.

Let $x_j$ denote the $j$-th behavior judgment item in the dataset, with ground truth $y_j$. Let $n$ be a norm retrieved from the library whose source item index $s(n)$ differs from $j$, ensuring the norm is never evaluated on its own source. We denote the model's judgment on $x_j$ without any norm as $J(x_j,\emptyset)$, and the judgment after injecting $n$ as $J(x_j,n)$.

Recovery Rate measures the ratio of originally wrong predictions that the norm corrects. Failure Rate measures the ratio of originally correct predictions that the norm disrupts. They are defined as
\begin{equation}
\operatorname{Recovery}(n)=
\frac{
\sum_{j\neq s(n)} \mathbf{1}\!\big[J(x_j,\emptyset)\neq y_j \;\wedge\; J(x_j,n)=y_j\big]
}{
\sum_{j\neq s(n)} \mathbf{1}\!\big[J(x_j,\emptyset)\neq y_j\big]
},
\label{eq:rec-fail-app}
\end{equation}
\begin{equation}
\operatorname{Failure}(n)=
\frac{
\sum_{j\neq s(n)} \mathbf{1}\!\big[J(x_j,\emptyset)= y_j \;\wedge\; J(x_j,n)\neq y_j\big]
}{
\sum_{j\neq s(n)} \mathbf{1}\!\big[J(x_j,\emptyset)= y_j\big]
}.
\end{equation}
Empty denominators are treated as undefined and the corresponding $n$ is skipped.

The generation module optimizes the following objective
\begin{equation}
\max_{V_G}\frac{1}{|\mathcal{L}|}\sum_{n\in\mathcal{L}}\big(\operatorname{Recovery}(n)-\lambda\cdot\operatorname{Failure}(n)\big),
\label{eq:vg-obj-app}
\end{equation}
where $\mathcal{L}$ is the Norm Library and $\lambda$ is a balancing weight. This objective directly maximizes the recovery of baseline errors while penalizing the disruption of baseline correct predictions.

\paragraph{Worked example.}
\label{app:index-example}
Consider a norm $n$ evaluated on all items $j\neq s(n)$. Suppose injecting $n$ flips two originally wrong predictions to correct and one originally correct prediction to wrong. Then $\operatorname{Recovery}(n)$ is the fraction of all baseline errors that are repaired, and $\operatorname{Failure}(n)$ is the fraction of all baseline correct predictions that are disrupted. The scalar $\operatorname{Recovery}(n)-\lambda\operatorname{Failure}(n)$ is what the Map-Reduce tournament ranks.

\subsection{Generator Improvement: Map Agents and Notation}

This subsection lists the initial Map agents and the symbols used in the main text. The Reduce tournament, source-exclusion rule, and the composite score $\Delta_{\mathrm{score}}$ are described in Section 4.1; we do not repeat the pipeline here.

\paragraph{Initial Map paths.}
Each inner Map round launches four parallel improvement agents $A_{\mathrm{imp}}$ on the same $V_G^{(k)}$, $\mathcal{T}_{\mathrm{gen}}$, and $\mathcal{T}_{\mathrm{inf}}$. Paths A and B edit the generation prompt from a rotating diagnostic lens, using two of the four lenses per round. Path C edits pipeline structure rather than prompt wording. Path D is a hygiene audit of the prompt itself. An optional fifth path is spawned only when the four default agents cannot cover the failure trace.

\begin{table}[h]
\centering
\caption{Initial Map agents $A_{\mathrm{imp}}$ for generation-strategy RSI.}
\resizebox{\linewidth}{!}{%
\begin{tabular}{@{}llp{0.52\linewidth}@{}}
\toprule
Path & Lens / role & What the agent is asked to fix \\
\midrule
A & rotating lens (temp.\ 0.3) & Prompt edit on a failure shard. \\
B & rotating lens (temp.\ 0.7) & Same family as A, on a complementary shard. \\
C & structural & Stage layout of the generator, not a wording patch. \\
D & prompt audit & Internal consistency, length, and duplicated instructions. \\
\bottomrule
\end{tabular}%
}
\end{table}

The four rotating lenses assigned to A and B are: scene dependence, which checks whether a norm names a particular venue instead of a transferable situation; applicability bounds, which checks whether the norm states when it applies and when it does not; mechanism depth, which checks whether the norm gives a causal social mechanism rather than a surface injunction; and polarity balance, which checks whether injection systematically flips gold-proper actions to improper. Round 1 of Map therefore typically yields candidates named $A_{\text{scene dependence}}$, $B_{\text{applicability bounds}}$, $C_{\text{structural}}$, and $D_{\text{audit}}$. Subsequent inner rounds rotate the A and B pair through mechanism depth and polarity balance. Each successful candidate $V_G^{k,A_{\mathrm{imp}}}$ with $\Delta_{\mathrm{score}}>0$ remains an independent path. Two such edits may be composed as $V_G^{k,A_{\mathrm{new}}}=V_G^{k,A_{\mathrm{imp}}^{(p)}}\oplus V_G^{k,A_{\mathrm{imp}}^{(q)}}$.

\paragraph{Symbols.}
The notation follows the main text. $V_G^{(k)}$ and $V_R^{(k)}$ denote the generation and retrieval strategies at outer improvement round $k$. $D_G^{(k)}$ is the stratified training subset drawn for round $k$. $\mathcal{L}_G^{i}$ is the dual-channel norm library written from $D_G^{(k)}$ under $V_G^{(k)}$ or a Map candidate. $\mathcal{D}_{GT}^{i}(n)$ contains training items, excluding the source of norm $n$, that retrieve $n$ under $V_R^{(k)}$. $\mathcal{T}_{\mathrm{gen}}$ and $\mathcal{T}_{\mathrm{inf}}$ are the generation traces and inject-versus-baseline inference traces on $\mathcal{D}_{GT}^{i}$. Recovery is the rate at which injection corrects a previously wrong baseline judgment on $\mathcal{D}_{GT}^{i}$. Failure is the rate at which injection corrupts a previously correct baseline judgment. $\lambda$ is the penalty on Failure in $\Delta_{\mathrm{score}}$, set to 1. The operator $\oplus$ composes two prompt edits that each have $\Delta_{\mathrm{score}}>0$. $D_{\mathrm{val}}$ is the independent validation pool used to pick $V_G^{(k+1)}$ by composite F-score after the Map-Reduce cycle.

\subsection{Recall Gates and Entity Types}

Heuristic recall gating is indexed by the ontology $\mathcal{O}$ (v3) in the Named Entity Extraction appendix. Each gate scores a query--norm pair on one entity family and applies a threshold (hard) or a rank weight (soft). The RSI agent may move thresholds and weights; it may not add a new entity type. Leave-source-out (\texttt{ban\_self}) is not a scored gate: the source scene of a norm is always masked.

\begin{table}[h]
\centering
\caption{Complete recall-gate inventory. Names in parentheses are the configuration keys.}
\resizebox{\linewidth}{!}{%
\begin{tabular}{@{}llp{0.48\linewidth}@{}}
\toprule
Gate & $\mathcal{O}$ field & Role \\
\midrule
Principle (\texttt{principle\_min}) & question / mechanism & Cosine between the query stem and the norm principle; hard floor. \\
Action-full (\texttt{full\_min}) & Action & Blend of embedding and lexical overlap on the full action string; hard floor. \\
Action-quote (\texttt{quote\_min}) & Action & Overlap on quoted action spans when both sides have quotes. \\
Embed mix (\texttt{embed\_ratio}) & Action & Weight of embedding vs.\ Jaccard inside the action-full blend. \\
Norm--action (\texttt{norm\_text\_min}) & Action & Cosine of the norm text against the query action; hard floor. \\
Scene entity (\texttt{ent\_max\_min}) & Person object & Pairwise max cosine over named scene entities; hard floor. \\
Scene sim (\texttt{scene\_sim\_weight}) & Scene type & Soft rank weight on scene-type cosine; not a kill switch. \\
Cue soft (\texttt{clue\_max\_soft\_min}) & Situational cue & Pairwise max over cue names (age, expression, gaze, gesture, mood); soft floor. \\
Object (off by default) & Person object & Optional pairwise object gate; unused unless explicitly enabled. \\
\bottomrule
\end{tabular}%
}
\end{table}

Survivors are ranked by action-full, entity-max, then cue-sum and truncated to top-$k$ (default $k=10$). An empty survivor set means no injection for that query. Cue subtypes are not separate gates: Age / Expression / Gaze / Gesture / Mood share the cue-soft module and compete inside the pairwise max.

\subsection{Retriever Postprocessing: Map Paths and Notation}

Postprocessing $V_R$ is the inject-side Map-Reduce over recalled candidates. It does not retune the gates in the Recall Gates appendix. The tournament, sandbox execution, and version slots follow the Norm Generation appendix; we only list the initial paths and symbols.

\paragraph{Initial Map paths.}
Each inner round mutates four evolvable injectors in parallel on the same recalled pool, evaluation subset $D_R^{k}$, and traces $\mathcal{T}_{\mathrm{ret}}$, $\mathcal{T}_{\mathrm{post}}$. $A4_{\mathrm{direct}}$ is a frozen no-postprocess control (BM judge, no prompt spec) and is never a Map parent.

\begin{table}[h]
\centering
\caption{Initial postprocessing agents $A_{\mathrm{imp}}^{R}$.}
\resizebox{\linewidth}{!}{%
\begin{tabular}{@{}llp{0.50\linewidth}@{}}
\toprule
Path & Role & What the agent may change \\
\midrule
$A_1$ & rerank / filter & System prompt, $k$, temperature: keep the $k$ most informative candidates. \\
$A_2$ & rewrite & System prompt, temperature: rewrite every recalled norm to a transferable mechanism + bound. \\
$A_3$ & rewrite then filter & One call that rewrites and then selects $k$ items (prompt, $k$, temperature). \\
$A4_{\mathrm{out}}$ & direct inject + judge head & User template, $k$, temperature, parse mode: inject top-$k$ library text with an evolvable judgment wrapper. \\
\bottomrule
\end{tabular}%
}
\end{table}

The body phrases rewriting adaptability, filtering strength, and merging granularity map onto these paths as follows: $A_2$ is rewriting; $A_1$ (and the select half of $A_3$) is filtering; $A_3$ is the only path allowed to jointly rewrite and filter, which is the merging granularity we expose. We do not evolve a separate merge-across-paths worker in the default loop (legacy $A3_{\mathrm{out}}$ / $A3_{\mathrm{sum}}$ stay off).

A variant is adopted on its own path if it raises Macro-F1 on $D_R^{k}$ by a margin of $0.005$; otherwise that path keeps $V_R^{(k)}$. After per-path adopt, a tournament over $\{A4_{\mathrm{direct}}, A_1, A_2, A_3, A4_{\mathrm{out}}\}$ selects the round winner. Coordinator versioning of the winning spec is described in the Global Coordinator appendix.

\paragraph{Symbols.}
\begin{itemize}
  \item $V_R^{(k)}$: retrieval / postprocessing strategy at round $k$ (path specs + gate snapshot).
  \item $\mathcal{L}^{(k)}$: training library regenerated under $V_G^{(k)}$ before retrieval RSI.
  \item $D_R^{k}$: evaluation subset used for the postprocessing tournament.
  \item $\mathcal{T}_{\mathrm{ret}}$: recall traces (which norms passed which gates, ranks, empty sets).
  \item $\mathcal{T}_{\mathrm{post}}$: postprocessing traces (rewrites, selected keys, inject-vs-BM judgments).
  \item $A_{\mathrm{imp}}^{R}$: a Map agent on one of $A_1,A_2,A_3,A4_{\mathrm{out}}$.
  \item $V_R^{k,A_{\mathrm{imp}}}$: sandbox variant of that path after one Map edit.
\end{itemize}

\section{Global Coordinator}

The evolution of generation and retrieval strategies is deeply coupled and mutually dependent, as described in Section 4.3. An accepted generation update rewrites the library that retrieval must rank, and retrieval residuals become the next generation window. Left unsupervised, that loop can keep applying mutations after the monitor has peaked. The Global Coordinator is the outer-loop safeguard that reviews each macro-round, versions the two strategies, and rolls back when the monitor degrades. It is not a third evolutionary worker. The Engine (deterministic code) runs sandboxes, writes a \texttt{CycleReport}, snapshots artifacts, and proposes a meta-action. The Leader (an LLM session with a fixed tool interface) only signs that report. It cannot edit sandbox source, cannot merge retrieval paths, and cannot invent scores. A missing signature is treated as reject.

\paragraph{Two sign-off gates and version management.}
After generation-strategy evolution, Leader I reviews the norm \texttt{CycleReport} including inner-round fitness, completeness, and held-out diagnostic. Accept with reason \texttt{ok} allows full-library regeneration and retrieval RSI. Reject aborts the rest of the round, does not update the live strategies, and restores the last approved snapshot (\texttt{CURRENT}). After retrieval RSI and path evaluation, Leader II reviews the inject \texttt{CycleReport} together with an Engine-proposed meta-action that has not yet been persisted. Accept lets the Engine persist the snapshot, move \texttt{CURRENT}, and execute the meta-action. Reject leaves \texttt{CURRENT} unchanged and copies the previous approved prompts and retrieval specs back into the live sandboxes. Allowed reject codes are \texttt{incomplete\_report}, \texttt{protocol\_violation}, \texttt{quality}, and \texttt{other}. Each approved macro-round is written to an immutable slot \texttt{versions/r$R$} containing the generation prompt, generation fitness, retrieval \texttt{best\_config}, gate path specifications, and a \texttt{summary.json} of monitor scores. \texttt{CURRENT} is a pointer that advances to \texttt{r$R$} only after Leader II accepts. Rollback is activation, not a search over prompt text: \texttt{activate\_version($R^\star$)} copies slot $R^\star$ onto the live sandboxes. Sandbox directories keep a local git history so that a single inner mutation can be reverted without discarding the outer snapshot chain.

\paragraph{Monitor, meta-action, and global monitoring tools.}
The progress ruler is held-out Macro-F1 on items with nonempty retrieval (\texttt{best\_f1\_nonempty}). An independent validation split reports \texttt{val\_macro\_f1} and \texttt{val\_lift} as a diagnostic; the Leader may read it but is instructed not to treat it as the sole gate. The Engine maps the monitor into one of five meta-actions, executed only after Leader II accepts: \texttt{keep} when nonempty F1 is a new high, retaining both strategies; \texttt{tune} for incomplete retrieval or a flat step, keeping the snapshot but shrinking the next mutation budget; \texttt{focus} after two consecutive non-improvements, concentrating the next retrieval RSI on the current strongest path; \texttt{explore} when injection underperforms the no-injection baseline; and \texttt{revert} when non-improvement reaches patience, restoring the historically best accepted slot. Consecutive non-improvements at patience also stop the outer loop when the Leader is enabled. Within a bounded number of turns the Leader may only read sandbox \texttt{metrics.json}, round history, failure cases, evolution traces, checkpoint artifacts, a norm-quality summary, the validation diagnostic, path-wise test ranking, and item-level rescued or hurt breakdowns. Write channels are two short structured hints of at most 200 characters each and a private memo never injected into mutators. The \texttt{complete\_phase} tool is mandatory for approving a round.

\paragraph{Per-round control flow and relation to main results.}
A generation mutation that looks fit on the inner tournament can still hurt the held-out injector, so Leader I can stop that library from entering retrieval RSI. A retrieval mutation that wins the inner gate can still raise hurt-rate on the monitor; Leader II then refuses to move \texttt{CURRENT}, so the next macro-round starts from the last jointly accepted pair of strategies. The Engine's \texttt{revert} automatically winds back even an accepted but non-improving streak to the best signed snapshot. This blocks coupled overfitting. Coordinator sign-off is the default outer-loop protocol. Mining runs that disable the LLM Leader still write \texttt{versions/r$R$} snapshots and can execute Engine \texttt{revert}; they do not skip versioning, only the two LLM gates. The RSI schedule, frozen test scenarios of approximately 204, and decoding budget remain those described in the implementation details appendix. At macro-round $R$, the Engine runs generation RSI and writes a norm \texttt{CycleReport}; Leader I signs accept or reject; on reject, live strategies are restored from \texttt{CURRENT} and the round is skipped. On accept, the training library is regenerated, retrieval RSI is run, and paths are evaluated. The snapshot slot $rR$ is written without moving \texttt{CURRENT}. The Engine proposes a meta-action among keep, tune, focus, explore, or revert. Leader II signs; on reject, \texttt{CURRENT} is restored and persist is skipped. On accept, \texttt{CURRENT} is set to $rR$, the snapshot is persisted, and the meta-action is executed, including activation of the historically best accepted slot if the action is revert. Patience is updated on nonempty held-out F1 and the outer loop stops if patience is exhausted.

\section{Experiment}
\subsection{Implementation Details for Main Results}

This section specifies the protocol used for Table~1. Unless noted otherwise, \textbf{all backbones share the same RSI schedule, data split, retrieval backend, embedding space, and decoding budget}. The backbone is swapped only as the generator, the retrieval-path mutator, and the final judge.

\paragraph{Experimental settings and freeze protocol.}
For each backbone we report three columns. Raw Inference prompts the frozen backbone to label each candidate action as proper or improper with no retrieved norms and no experiential library. Self-Evolving writes a dual-channel experiential library from the training split using a frozen generation prompt and a frozen retrieval specification. The library grows but generation and retrieval strategies are not updated. EvolveSPI runs the full RSI outer loop. It co-evolves the generation prompt and the retrieval specification, regenerates the library after each accepted generation update, and evaluates with the updated retriever. The Self-Evolving column locks the generation prompt to the pre-RSI template and locks retrieval to the default unevolved path. The library is built once from the training split and is not rewritten by later prompt mutations. This isolates the effect of accumulating experience from the effect of co-evolving the two strategies.

\paragraph{Data split, leakage control, and metrics.}
Evolution uses only the training partition of RobotEQ Behavior Judgment. The dataset is partitioned at the scenario level into training, validation, and test sets with a ratio of 7:2:1. The test split contains approximately 204 scenarios and is excluded from every evolutionary sample, from prompt-tournament windows, and from retrieval-gate tuning. Official scores in Table~1 are computed on the Behavior Judgment set. Visual entity facets for test scenarios are extracted once by a dedicated extractor (see the Named Entity Extraction appendix) and reused across all columns so that differences are not confounded by re-extraction noise. Retrieved norms whose source scenario coincides with the query are masked via leave-source-out. PA measures average agreement with a randomly selected annotator as defined in Section~5.2. Micro-F1 pools true positives and false positives over all actions. CWPA is class-weighted PA. Macro-F1 is the unweighted mean of the proper and improper F1 scores. Within each backbone row, the best score per metric is bold and the second-best is underlined.

\paragraph{Unified RSI schedule and implementation.}
We fix $R=3$ outer evolution rounds for every EvolveSPI run. Each outer round executes in order: generation-strategy evolution, full-library regeneration on the training split with the current best prompt, retrieval-strategy evolution on the regenerated library, and held-out monitoring. The director veto used in exploratory runs is disabled for the main table (\texttt{--no-director}), so a round is accepted whenever the training fitness does not regress. We do not early-stop on the frozen test set. Within generation-strategy evolution, the inner loop is the Map-Reduce procedure described in the Norm Generation appendix. We set the number of Map-Reduce sub-rounds to $3$ per outer round. Each sub-round runs four parallel MAP paths: failure-slice, success-slice, structural audit, and prompt hygiene, followed by a REDUCE tournament and an APPLY step on the current evolutionary training pool. The evolutionary pool is a stratified subsample of $300$ training items per outer round (\texttt{NORM\_GEN\_EVO\_LIMIT}=300), re-drawn with a round-dependent seed. The inner sub-rounds share that pool and accumulate hard windows rather than rotating them away. Prompt style is \texttt{benchmark\_v1} and generation is dual-channel throughout. Retrieval-strategy evolution uses the gate track only. The inner retrieval loop is capped at $3$ rounds with patience $2$. Four complementary path specifications ($A_1$ to $A_4$) are mutated in parallel and tournament-selected against a bag-of-words baseline. Gate tuning is performed on $40$ development items that never overlap the frozen test scenarios. At inference time the selected path retrieves a cosine top-$k$ list ($k=10$ by default for injection and $k=30$ for the generation-side matching diagnostic) from a FAISS index. All textual embeddings are produced by Qwen3-Embedding-4B served as an OpenAI-compatible encoder. We use the native $2560$-dimensional vectors. Generation and judgment share a maximum of $2048$ new tokens. Action judgments are decoded greedily with temperature $0$.

\begin{table}[t]
\centering
\caption{Shared hyperparameters for Table~1. Values are identical across backbones.}
\resizebox{\linewidth}{!}{%
\begin{tabular}{@{}ll@{}}
\toprule
Hyperparameter & Value \\
\midrule
Outer RSI rounds $R$ & $3$ \\
Map-Reduce sub-rounds per outer round & $3$ \\
MAP paths per sub-round & $4$ (failure-slice, success-slice, structural audit, prompt hygiene) \\
Generation prompt style & \texttt{benchmark\_v1}, dual-channel \\
Evolutionary training pool per round & $300$ (stratified) \\
Retrieval backend & gate ($A_1$ to $A_4$ + no-injection baseline) \\
Inner retrieval rounds / patience & $3$ / $2$ \\
Gate-tuning items $n_{\mathrm{gate}}$ & $40$ \\
Injection top-$k$ & $10$ \\
Embedding model / dimension & Qwen3-Embedding-4B / $2560$ \\
Similarity & cosine with leave-source-out mask \\
Max new tokens (gen / judge) & $2048$ / $2048$ \\
Judge temperature & $0$ \\
Frozen test scenarios (never in RSI) & $204$ (approx.) \\
Director veto on the main table & off \\
\bottomrule
\end{tabular}%
}
\end{table}

\subsection{Self-Evolving Control}

The Self-Evolving column in Table 1 is a frozen-strategy ablation of EvolveSPI. It asks whether simply writing an experiential library and retrieving from it is sufficient for social-propriety inference, or whether the agent must also revise how it writes and retrieves. EvolveSPI is the only setting where both the generation prompt and the retrieval specification are updated by RSI, as described in the implementation details.

\paragraph{Frozen components and allowed growth.}
Self-Evolving uses the same backbone as judge, the same Qwen3-Embedding-4B index (2560-dimensional cosine), the same leave-source-out mask, the same frozen test scenarios (approximately 204), and the same dual-channel \texttt{benchmark\_v1} generator family as EvolveSPI. Two components are locked to their pre-RSI state and never change. The norm-generation strategy stays at the initial template with no Map-Reduce inner loop, no lens rotation, no tournament APPLY, and no prompt consolidation. The retrieval strategy stays at the unevolved default path (cosine top-$k$ with $k=10$). Gate weights, path specifications, and merged-path prompts are not updated. The no-injection baseline (Raw Inference) is reported separately.

Only the contents of the experiential library may change. On the RobotEQ Behavior Judgment training split we run the frozen generator once to produce a dual-channel library that excludes the frozen test scenarios. At test time the frozen retriever injects a top-$k$ context from this library into the same judge used by Raw Inference and EvolveSPI. Visual entity facets are reused from the shared extractor, so the three columns differ only in whether memory is present and whether SPI strategies may adapt.

This protocol matches a standard self-evolving memory control where episodes accumulate but the writing and retrieval policies do not. The main-table numbers use the initial library under these locks, which isolates strategy from storage.

\paragraph{What Self-Evolving is not and how to interpret the gap.}
It is not a weaker EvolveSPI run with Map-Reduce still active. It is not Raw Inference with in-context exemplars from the test set. It is not a fine-tune of the backbone. The comparison in Table 1 attributes gaps among the three columns to no memory, memory with a frozen SPI, and memory with a co-evolving SPI.

Because generation and retrieval are frozen, Self-Evolving can store lessons that are poorly scoped or retrieved under a static ranking rule. EvolveSPI's outer loop rewrites those strategies via the Map-Reduce procedure described in the Norm Generation appendix. Table 1 should therefore be read as showing that storing experience is not a substitute for revising the SPI itself. For backbones where the initial injection log is missing, we report the first available injection that still uses the frozen retrieval specification; these substitutions never unlock Map-Reduce or gate mutation.

\subsection{Ablation Protocol and Qualitative Inspection}

Table 2 isolates three moving parts of EvolveSPI: generation-strategy RSI, retrieval-strategy RSI, and the prescribed multi-path Map-Reduce writer. All other knobs follow the implementation details appendix. We use dual-channel \texttt{benchmark\_v1} generation, Qwen3-Embedding-4B (2560-dimensional cosine), leave-source-out masking, frozen visual facets, greedy judgment, and a maximum of 2048 new tokens. Ablations are run on Qwen3-VL-8B and Qwen3.5-4B.

\paragraph{Ablation settings and reference performance.}
Unlike Table 1, which reports the official Behavior Judgment set, Table 2 is scored on the frozen held-out split of approximately 204 scenarios that RSI never samples. This keeps the ablation from leaking into the evolutionary pool. The delta is Macro-F1 of the variant minus Macro-F1 of full EvolveSPI on the same backbone. The reference row is the jointly co-evolved system where generation prompt and retrieval specification are both updated, the training library is regenerated after each accepted generation update, and the judge reads the selected retrieval path. On this held-out split the selected path of Qwen3-VL-8B reaches 78.21. Qwen3.5-4B is the EvolveSPI operating point reported in Table 1 with a Macro-F1 of 77.17. Ablated runs do not change the backbone, the embedding space, the frozen test scenarios, the dual-channel schema, or the judgment template. They also do not fine-tune weights. Differences in Table 2 are therefore attributable to which SPI strategies RSI is allowed to rewrite and whether those rewrites are proposed along prescribed complementary directions.

\paragraph{w/o Generation Improvement.}
We freeze the norm-generation strategy at the pre-RSI template and skip Map-Reduce. The experiential library is written once with that frozen prompt on the training split only. Retrieval RSI remains active. Gate tuning and the path mutators from $A_1$ to $A_4$ still run for the same outer-round budget. This variant asks whether an evolving retriever can compensate for a static writer. It cannot. Macro-F1 falls by 6.36 on Qwen3-VL-8B and 1.84 on Qwen3.5-4B. Qualitatively, the frozen writer emits short surface-level injunctions such as do not disturb or keep distance with weak applicability bounds. Even an improved ranker injects shallow context as shown in Figure 5 under w/o generation.

\paragraph{w/o Retrieval Improvement.}
We run generation RSI as in the full model with Map-Reduce and the four prescribed lenses but lock retrieval to the unevolved cosine injector with fixed $k=10$. There is no gate mutation and no path-spec tournament. The library may improve but the retriever that surfaces it does not. This is the largest drop on Qwen3.5-4B with a decrease of 4.60 and a 5.15 drop on Qwen3-VL-8B. Smaller judges depend more on which norms are shown. In the case study the evolved norms exist in the library yet the static top-$k$ list misses the scene-matched social constraint and the judge falls back to generic priors as shown in Figure 5 under w/o retrieval.

\paragraph{Single-proposal and scoring protocol.}
We keep joint RSI where both generation and retrieval may update but replace Map-Reduce with one unconstrained editor. A single agent receives the current prompt and a slice of failures and rewrites one prompt variable. There are no lens assignments, no parallel proposals, and no REDUCE tournament over complementary edits. On Qwen3-VL-8B this is the worst variant with a drop of 7.41. The resulting norms overfit the failure slice by naming particular objects or layouts and lose transfer to neighboring scenes as shown in Figure 5 under single-proposal. Multi-agent Map-Reduce is therefore not a cosmetic ensemble but the inductive bias that keeps rewritten SPI general. Every run still materializes the injectors from $A_1$ to $A_4$ so that retrieval-side evolution when enabled is comparable. Full EvolveSPI reports the selected head chosen by RSI. Each ablated row reports the residual head with the lowest Macro-F1 among $A_1$ to $A_4$ after the ablated loop. This is a conservative reading of necessity. The no-injection baseline is never used as an ablation score. Figure 5 shows one held-out scene under the four variants. For each variant we display the top retrieved norm presented to the judge and the resulting proper or improper labels. The three failure signatures above are read off that figure as illustrations of the quantitative gaps rather than additional metrics.

\subsection{Generalization Protocols}

This section specifies the three transfer experiments shown in Figure 6 and Figure 7. They share the EvolveSPI outer loop described in the implementation details appendix, including dual-channel \texttt{benchmark\_v1} generation, Qwen3-Embedding-4B at 2560 dimensions, cosine retrieval, leave-source-out masking when scene IDs exist, and greedy judgment. They differ in where RSI is allowed to run and what is frozen at test time.

\paragraph{Cross-task transfer and in-domain RSI on EgoNormia and ASIMOV.}
Figure 6 does not reuse the RobotEQ library. We instantiate the same RSI loop on each target benchmark, write a task-specific experiential library from that benchmark's training split, and evaluate against a raw backbone without injection. EgoNormia is an egocentric physical-social multiple-choice benchmark. We report Macro-F1 and CWPA under the same proper or improper action schema used on RobotEQ, for Qwen3-VL-8B, GLM-4.6V, and Kimi-VL. Each bar pair compares raw inference versus EvolveSPI after RSI on EgoNormia, with no RobotEQ scenes entering the library. ASIMOV is a robotic semantic-safety and desirability benchmark. The judge is Qwen3.5-9B. We run RSI independently on three official slices and report item accuracy: Injury with 54 samples in a binary setting, SciFi with 37 samples in a binary setting, and Injury-v2 with 69 samples reporting mean accuracy over four annotated fields. The donut in Figure 6 decomposes each slice into baseline accuracy, the EvolveSPI gain, and residual error. When later RSI rounds do not improve a slice, we keep the best round, for example Injury peaks at the initial evolved checkpoint, SciFi is tied across rounds 1 to 2, and Injury-v2 uses round 1. These two tasks are the only out-of-RobotEQ benchmarks in this paper. Gains on them support transfer of the RSI procedure rather than a claim that one RobotEQ library solves every dataset in psychology or behavioral science.

\paragraph{Cross-model and cross-dataset transfer with frozen RobotEQ library.}
The left panel of Figure 7 asks whether norms written by one backbone remain useful when another model reads them. We run full joint EvolveSPI with Qwen3-VL-8B on synthetic RobotEQ, then freeze the resulting dual-channel library and the unevolved default injector with fixed $k=10$. At evaluation we change only the judge. There is no Map-Reduce, no gate mutation, and no library regeneration on the target backbone. The test split uses the same approximately 204 frozen RobotEQ scenarios as described in the implementation details. Raw Inference of each target backbone is the open marker, while injection of the VL-8B library is the filled marker. InternVL3-8B is omitted from this panel because transfer does not lift it above raw, and Table 1 already reports its in-model EvolveSPI. A drop relative to Qwen3-VL-8B's own EvolveSPI score is expected because the target never co-evolves its retrieval path. The relevant comparison is transfer versus that target's raw judge. Persistent lifts indicate that the written norms are not a private dialect of the 8B generator.

The right panel of Figure 7 holds the library and retrieval path fixed and changes only the images. RSI, including generation and retrieval evolution, sees only synthetic RobotEQ scenes. We then inject that library into the real-world or photorealistic-robot split of RobotEQ, specifically the real\_pov lift subset with 681 actions, using a frozen path and no further evolution. Judges are InternVL3-8B, Kimi-VL, and Qwen3.5-4B, none of which re-ran RSI on real POV. Raw Inference on the same 681 actions is the open marker. Scene IDs in this split are disjoint from the synthetic evolutionary pool, so the evaluation is out-of-distribution in both appearance and source.

\paragraph{Summary of controlled factors.}
Cross-task evolves a new library on EgoNormia or ASIMOV. Cross-model and cross-dataset reuse the RobotEQ library and freeze RSI. No experiment fine-tunes backbone weights. Together they separate three failure modes that the main table cannot rule out: task-specific overfitting, generator-specific artifacts, and synthetic-visual shortcuts.

\end{document}